\documentclass[10pt,twocolumn,letterpaper]{article}

\usepackage[pagenumbers]{cvpr} 

\usepackage{cuted}       
\usepackage{currfile}
\usepackage{caption}
\usepackage{graphicx}
\usepackage{amsmath,amssymb}
\usepackage{booktabs}
\usepackage{multirow}
\usepackage{adjustbox}   
\usepackage{xspace}
\usepackage[dvipsnames]{xcolor}
\usepackage[table]{xcolor}
\usepackage{float}
\usepackage{tikz}
\usetikzlibrary{arrows.meta,positioning,calc}
\DeclareMathOperator*{\argmax}{arg\,max}

\newcommand{\pending}[1]{{\color{BurntOrange}\textbf{[PENDING\if\relax\detokenize{#1}\relax\else: #1\fi]}}}
\newcommand{\pendingbox}[2]{%
  \fcolorbox{BurntOrange}{BurntOrange!8}{\parbox{#1}{\centering\small\color{BurntOrange!70!black}\textbf{PENDING}\\[2pt]#2}}}

\newcommand{\prior}{text prior\xspace}
\newcommand{\sparse}{Sparse-YFCC\xspace}
\newcommand{\dense}{Dense-YFCC\xspace}
\newcommand{\ptext}{p_{\text{text}}}

\newcommand{\acc}[1]{acc@#1}
\AtBeginDocument{\crefname{appendix}{Supp.~Sec.}{Supp.~Secs.}\Crefname{appendix}{Supp.~Sec.}{Supp.~Secs.}}
\makeatletter
\renewcommand\paragraph{\@startsection{paragraph}{4}{\z@}{1.5ex \@plus .5ex \@minus .2ex}{-1em}{\normalfont\normalsize\bfseries}}
\makeatother

\definecolor{cvprblue}{rgb}{0.21,0.49,0.74}
\definecolor{LGray}{gray}{0.97}
\usepackage[pagebackref,breaklinks,colorlinks,allcolors=cvprblue]{hyperref}

\def\confName{CVPR}
\def\confYear{2027}

\title{Know Where Photos Don't: A Place-Knowledge Prior for Image Geolocation}

\author{Dinura Dissanayake \quad Vishal M.\ Patel\\
Johns Hopkins University\\
{\tt\small ddissan1@jh.edu, vpatel36@jhu.edu}
}

\begin{document}
\maketitle

\begin{abstract}
Worldwide image geolocators learn from geotagged images, yet these images cover the world unevenly.
In MP-16, the standard training set, 28\% of inhabited 71\,km cells contain no photos and 59\% have at most five photographers.
A gazetteer like GeoNames does not have this gap. We call a cell inhabited when GeoNames lists a populated place in it, so every inhabited cell, photographed or not, comes with a named place, region, and country.
We turn this knowledge into a training-free prior that plugs into any geolocator.
CLIP matches the query photo against GeoNames descriptions of 15,850 inhabited cells, and the resulting \prior re-scores the candidates that the geolocator proposes with no geotagged training photos and no retraining. A few hyperparameters per model are selected on a labeled validation split under one rule.
Across four distinct geolocator families (GeoCLIP, G3, GeoRanker, and the OSV-5M baseline) and five test sets, it significantly improves 31 of 38 comparisons and never significantly hurts at 200\,km or beyond.
On held-out images from sparse cells, it adds 2.1 to 11.5 points at 750\,km and enables GeoCLIP to match or exceed zero-shot open MLLMs that we tested at country scale.
Used standalone, the prior is not beaten by any specialized geolocator at 750\,km in these sparse cells.
Geolocators pull ahead only as training coverage grows, and adding targeted photos to a retrieval database helps only the cells that receive them, confirming that visual coverage still matters at city scale.
Ablations verify that the gain comes from the correct place names rather than a population prior.
We release coverage-stratified test splits alongside a leakage audit of YFCC4k. Our project page \url{https://dinuransika.github.io/know-where-photos-dont/}
\end{abstract}

\section{Introduction}
\label{sec:intro}
\begin{figure}[!t]
\centering
\IfFileExists{fig/fig_scarcity_teaser.pdf}{%
  \includegraphics[width=\linewidth]{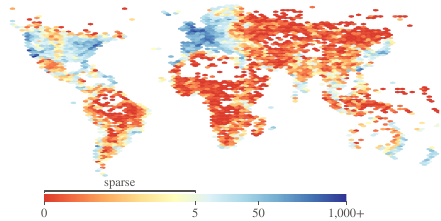}%
}{%
  \pendingbox{\linewidth}{\textbf{Scarcity heatmap} (\texttt{fig\_teaser.py}): hexagons of mean log(1 + MP-16 training photographers) over inhabited cells, red--yellow--blue centred on 5. One column, 1.6\,in tall.}%
}
\caption{\textbf{Where geotagged training photos are scarce.} MP-16 training photographers in the inhabited 71-km cells, averaged in each hexagon on a log scale. Of the 15,850 inhabited cells, 42.2\% have none and 71.4\% have at most five (\emph{sparse}). Sparse cells hold 30\% of the world's population but only 2.2\% of MP-16 training photos and 4.4\% and 2.8\% of the Im2GPS3k and YFCC4k benchmarks(\cref{sec:trail}).}
\label{fig:teaser}
\end{figure}

Worldwide image geolocation predicts where on Earth a photo was taken.
Methods span classification over geographic cells~\cite{Weyand_2016,seo2018cplanet,muller2018geolocation,10.1007/978-3-031-19839-7_12,clark2023we,Haas_2024_CVPR}, retrieval over geotagged photos or GPS coordinates~\cite{Hays:2008:im2gps,vo2017revisiting,geoclip}, and large multimodal models that reason over or rank retrieved neighbors~\cite{zhou2024img2loc,jia2024g3,jia2025georanker}.
Most recent methods train or retrieve on MP-16~\cite{larson2017benchmarking}, a corpus of 4.7M geotagged Flickr photos, and evaluate on Im2GPS3k and YFCC4k~\cite{vo2017revisiting}, which come from the same photo-sharing distribution.

That distribution is highly uneven (\cref{fig:teaser}).
When the inhabited world is split into equal-area 71 km cells, 42\% of these cells contain zero photos in our 1.1M-photo photographer-disjoint copy of MP-16 (28\% in the full set) and 71\% have five or fewer photographers, whereas standard benchmarks sample mostly from densely covered cells.
Where no one has uploaded a photo, a visual geolocator has nothing to retrieve or learn from.

Place names do not need photos.
A gazetteer lists the towns, regions, and landmarks of every inhabited place on Earth, and CLIP~\cite{radford2021learning} already aligns visual concepts with text.
We turn this into a \emph{training-free plug-in} for any geolocator (\cref{fig:method}). CLIP scores the query photo against GeoNames descriptions of 15,850 inhabited cells, and the resulting distribution over cells (the \prior) re-scores the candidates the geolocator already proposes.
It requires no geotagged photos and no retraining, uses only the geolocator's candidate coordinates and scores, and is governed by a single tuning rule across all models. 
Used standalone, the same classifier serves as a \emph{geotag-free reference}. Whenever a trained geolocator fails to beat it, its training photos add nothing measurable over place names for those photos.

We plug the \prior into four model families that work differently, spanning retrieval, retrieval-augmented generation, ranking and classification (\cref{sec:models}), namely GeoCLIP~\cite{geoclip}, G3~\cite{jia2024g3}, GeoRanker~\cite{jia2025georanker} and the street-view OSV-5M baseline~\cite{astruc2024openstreetview}.
On five test sets, including the 6,900 image test half of a new held-out Flickr set from cells with at most five MP-16 photographers, we find:

\begin{itemize}
\item \textbf{The \prior helps every family.} Under a single tuning rule, it improves 31 of 38 primary comparisons after Holm correction and never significantly hurts at 200\,km or beyond (\cref{sec:plugin}). On photos from sparse cells, it adds +8.0 points at 750\,km to GeoCLIP and +11.5 to OSV-5M. With this, GeoCLIP, a contrastive model, exceeds tested zero-shot open MLLMs up to 72B by 13.8 points where coverage is low and matches them where it is high (\cref{sec:mllm}).
\item \textbf{Where photos are missing, no specialized geolocator beats it.} Used standalone at 750\,km on photos from sparse cells, the text prior identifies the correct country more often than every visual model, and GeoCLIP's whole sparse gain at 200\,km comes from fixing country errors (\cref{sec:plugin,sec:ablation}).

\item \textbf{It leverages place names, not a population prior.} True cell descriptions beat descriptions shuffled within the country in all 19 model--set pairs at 750\,km (significantly in 18), and image-independent population or coverage priors, fused the same way, yield zero gain (\cref{sec:ablation}).
\item \textbf{Visual coverage still matters.} Within individual countries, the MP-16 models' lead over the prior grows by 4.0 to 7.5 points at 200\,km per tenfold increase in training photographers. Adding 57,587 targeted photos to the retrieval databases of G3 and GeoRanker raises their accuracy at 200\,km by 2.2 and 4.1 points in the cells that receive them, and not elsewhere, and adding a similar number of random photos (64,824) does nothing. Photos beat the prior at 25 and 200\,km, and at 750\,km the prior adds +1.5 on top of them (\cref{sec:coverage,sec:intervention}).
\end{itemize}

\paragraph{Contributions.} (1) A training-free text prior that improves four geolocator families under one tuning rule, using no geotagged training photos. (2) A coverage-stratified analysis showing that specialized geolocators trail place-name knowledge where training photos are scarce, and an intervention showing that targeted database photos close the gap. (3) Photographer-disjoint, coverage-stratified test splits and a leakage audit of YFCC4k.

\section{Related Work}
\label{sec:related}

\paragraph{Worldwide Geolocation.}
Classification methods partition the earth into geographical cells~\cite{Weyand_2016} and predict a cell with multiple partitions ~\cite{seo2018cplanet}, scene-aware hierarchies~\cite{muller2018geolocation, clark2023we}, transformer backbones~\cite{10.1007/978-3-031-19839-7_12}, and semantic geocells with auxiliary data~\cite{Haas_2024_CVPR}. Retrieval approaches match the query to geotagged images~\cite{Hays:2008:im2gps, vo2017revisiting}  or a gallery of GPS coordinates. GeoCLIP~\cite{geoclip} aligns images with a continuous GPS encoder and retrieves from a gallery of GPS coordinates. Recent methods use multimodal large language models (MLLMs) for geolocation. Img2Loc ~\cite{zhou2024img2loc} and G3~\cite{jia2024g3} prompt an MLLM with retrieved neighbors, and GeoRanker~\cite{jia2025georanker} learns to rank retrieved and generated candidates. StreetCLIP~\cite{haas2023learning} and OSV-5M baseline~\cite{astruc2024openstreetview} target street-view imagery. These works report averages on benchmarks drawn from the training distribution, whereas we stratify by how many training photographers cover each place and compare every model with a reference that uses no geotagged photos.

\paragraph{Text and place knowledge in geolocation.}
Prior work typically integrates text directly into the geolocation model, whether through zero-shot country and city prompts~\cite{haas2023learning}, image-GPS-text alignment~\cite{jia2024g3}, auxiliary training objectives~\cite{Haas_2024_CVPR} or MLLM-based chain of thought (CoT) reasoning~\cite{li2024georeasoner, zhou2024img2loc}.

These methods mix text and image in one predictor, so the contribution of language is hard to isolate, and we use a standalone text classifier instead. Bianco et al.~\cite{bianco2024enhancingworldwideimagegeolocation} ensemble GeoCLIP and GeoEstimation with trained predictors of satellite-mapped attributes (population density, land cover) and report gains in under-sampled areas, whereas our prior needs no training or geotagged photos and matches photos to place names.
Unlike training-free CLIP adapters such as Tip-Adapter~\cite{zhang2021tipadaptertrainingfreeclipadapterbetter}, which build a cache of labeled few-shot images, our prior uses no training images and plugs into geolocators other than CLIP.
Ensembling a zero-shot CLIP model with a fine-tuned one improves robustness under distribution shift~\cite{Wortsman_2022_CVPR}, and our plug-in is an output-space ensemble of this kind across model families.

\paragraph{Geographic coverage and bias.}
Traditionally, vision datasets, including geolocation datasets, over-represent some regions~\cite{shankar2017no}, hence accuracy drops for under-represented regions. In geolocation, the dependence on coverage is usually discussed per continent or per benchmark. We measure coverage per cell and per photographer, analyze it within the country, and test it by adding photos to a retrieval database.

MP-16~\cite{larson2017benchmarking}, Im2GPS3k and YFCC4k~\cite{vo2017revisiting} all come from Flickr. Classification methods excluded test photographers from training~\cite{vo2017revisiting,10.1007/978-3-031-19839-7_12}, but recent contrastive and retrieval-based geolocators train or retrieve on all of MP-16~\cite{geoclip,jia2024g3,jia2025georanker}. We audit YFCC4k for this leakage at the photographer level and keep our test sets photographer-disjoint from our training copy and retrieval database.

\section{Measuring Geolocation Where Photos Are Scarce}
\label{sec:setup}

\subsection{Training coverage}
\label{sec:coverage_def}
We divide the Earth into equal-area cells of approximately 71\,km (282 latitude rings and 101,184 cells \cref{sec:supp_settings}) and define a cell as \emph{inhabited} if it contains a GeoNames \cite{geonames} populated place (\texttt{cities500}), yielding 15,850 inhabited cells.
We define the \emph{coverage} of a test photo as the number of distinct MP-16 photographers whose training images fall within its cell.
We count photographers rather than raw images because a single user often uploads many shots from the same trip.
Coverage is computed on our filtered copy of MP-16 ($\sim$1.1M images), which was re-downloaded from Flickr using the same pipeline as the test sets. We dropped all photos by Sparse-YFCC photographers (26,309 photos from 1,057 photographers) and the 138 photos that are themselves YFCC4k test images. No photographer from Sparse-YFCC, Dense-YFCC, or Im2GPS3k appears in it.
In this photographer-disjoint subset, 42.2\% of inhabited cells contain zero training images (compared to 27.9\% and 59.2\% in the full 4.7M metadata release) and 71.4\% have at most five photographers (\cref{fig:teaser}). The released GeoCLIP, G3 and GeoRanker checkpoints were trained on the full set. We stratify by our copy because G3 and GeoRanker retrieve from it (without YFCC4k photographers) and Arms A and B train on it. Counting coverage in full MP-16 instead gives the same slopes, by at most 0.12 points per tenfold increase in photographers (\cref{sec:supp_addit_res}).

\subsection{Test sets}
\label{sec:sets}
\Cref{tab:sets} summarizes our five evaluation benchmarks, comprising two newly curated YFCC splits and three standard datasets.
\textbf{\sparse} contains 12.4k YFCC100M~\cite{thomee2016yfcc100m} photos (5,489 validation, 6,900 test) from inhabited cells with at most five MP-16 photographers. None of their photographers appears in our MP-16 copy or retrieval database, but 569 of the 777 test photographers have other photos in full MP-16, which the released checkpoints saw. On the 3,412 test photos by the other 208, no model significantly beats the text prior at 750\,km and the prior's gain stays significant for every model (\cref{sec:supp_addit_res}).
\textbf{\dense} serves as an in-domain control, consisting of 5,991 YFCC photos from cells with 6--20, 21--100 and over 100 photographers (about 2,000 each), with a country mix similar to \sparse's (\cref{sec:supp_models}).
We also evaluate on the standard \textbf{Im2GPS3k}~\cite{vo2017revisiting} and \textbf{YFCC4k}~\cite{vo2017revisiting} benchmarks.
To test generalization to a distinct visual domain, we sample 12,000 street-view images from the \textbf{OSV-5M}~\cite{astruc2024openstreetview} test split, capping each coverage stratum at 4,000 images.
\sparse, Im2GPS3k and OSV-5M are used for tuning, so each is split in half by photographer hash (by sequence for OSV-5M), and we report results on the held-out half only. Dense-YFCC and YFCC4k never enter tuning and are evaluated in full.

\begin{table}[t]
\centering\small
\setlength{\tabcolsep}{3pt}
\begin{adjustbox}{max width=\linewidth}
\begin{tabular}{lrll}
\toprule
Test set & Photos & Domain & Role \\
\midrule
Sparse-YFCC (ours) & 6,900 & Flickr, $\le$5 photogr./cell & scarcity test \\
\rowcolor{LGray}Dense-YFCC (ours) & 5,991 & Flickr, $\ge$6 photogr./cell & coverage control \\
Im2GPS3k~\cite{vo2017revisiting} & 1,426 & Flickr benchmark & no-harm check \\
\rowcolor{LGray}YFCC4k~\cite{vo2017revisiting} & 4,535 & Flickr benchmark & masked database \\
OSV-5M~\cite{astruc2024openstreetview} & 5,943 & street view & domain transfer \\
\bottomrule
\end{tabular}
\end{adjustbox}
\caption{For \sparse, Im2GPS3k, and OSV-5M, we report the held-out test halves of photographer-disjoint splits (sequence-disjoint for OSV-5M), reserving the validation halves for hyperparameter selection. \dense and YFCC4k are evaluated in full. ``Photogr./cell'' denotes the number of distinct MP-16 training photographers in the photo's 71\,km cell.}
\label{tab:sets}
\end{table}

\subsection{Geolocators}
\label{sec:models}
We evaluate released model checkpoints and reconstruct all retrieval databases to exclude test photographers.
For \textbf{GeoCLIP}~\cite{geoclip}, we use the released model (trained on full MP-16),  and augment its 100k-point gallery with one coordinate for every inhabited cell it originally missed. For controlled experiments, we also retrain its projection heads on our photographer-masked MP-16 subset (\emph{Arm A}) and on that subset augmented with YFCC photos from sparse cells (\emph{Arm B}) across three random seeds.
For \textbf{G3}~\cite{jia2024g3} and \textbf{GeoRanker}~\cite{jia2025georanker}, we pair released checkpoints with a retrieval database of 1,015,255 images (this copy does not include photos of YFCC4k photographers) and  Qwen3-VL-8B~\cite{bai2025qwen3vltechnicalreport} in place of GPT-4V as the MLLM that proposes candidate coordinates from the query and its retrieved neighbors.  Our stricter database lowers G3 and GeoRanker below their published accuracy, but GeoRanker still leads G3 by about 5 points at 25\,km on Im2GPS3k, as published. On all of Im2GPS3k the released GeoCLIP checkpoint scores 47.4\% and 66.6\% at 200 and 750\,km, about 3 points below the published numbers, and our added gallery points cost a further 0.8.
The \textbf{OSV-5M baseline}~\cite{astruc2024openstreetview} is evaluated using its public weights trained exclusively on street-view imagery without MP-16 exposure.
Finally, \textbf{StreetCLIP}~\cite{haas2023learning} serves as a zero-shot reference that predicts locations hierarchically.
Each model is compared with and without the prior using the same checkpoint, database and MLLM.

\subsection{Evaluation}
\label{sec:eval}
We report accuracy as the percentage of predictions falling within 1, 25, 200, 750, and 2500\,km of the ground-truth coordinates, focusing primarily on the 200\,km (region) and 750\,km (country) thresholds.
All comparisons are paired on the same photos, and photographer-macro averages give the same conclusions (\cref{sec:supp_addit_res}).
Because photos taken by the same photographer are correlated, we bootstrap over photographers (or sequences for OSV-5M) by resampling photographers with replacement $B{=}2{,}000$ times and recomputing the accuracy difference on the resampled photos. The 95\% CI spans the 2.5\textsuperscript{th} to 97.5\textsuperscript{th} percentiles of these differences.
The two-sided $p$-value is $p = \min\{1,\, 2\,(\min(n_{\le 0}, n_{\ge 0}) + 1)/(B + 1)\}$, where $n_{\le 0}$ and $n_{\ge 0}$ count resamples with a difference at or below and at or above zero, respectively, and the $+1$ keeps $p$ above zero when no resample crosses zero~\cite{davison1997bootstrap}.
Confidence intervals are not corrected for multiple testing unless otherwise stated.
\section{A Place-Name Prior}
\label{sec:method}

\subsection{Cell descriptions}
For every inhabited cell $c$ we write up to 11 short descriptions from GeoNames (10.1 on average, 160,249 in total). They cover its two largest towns (``A photo taken in town, region, country.''), the largest town again with ``near'', its first-level administrative region, its country, and up to three named natural features such as lakes, mountains and rivers, with two descriptions each.
We encode them with the CLIP ViT-L/14-336 text encoder~\cite{radford2021learning}, average the normalized embeddings per cell and renormalize, giving one text vector $t_c$ per cell.
We keep CLIP's own embedding space. Passed through GeoCLIP's image head, the descriptions of cells with zero training photos land within 750\,km of their cell less often than the country centroid (53.8\% vs 59.3\%, CLIP L/14). In raw CLIP space, the text prior does at least as well as GeoCLIP itself on test photos from those cells (22.2\% vs 18.6\% within 750\,km, $n{=}3{,}028$).

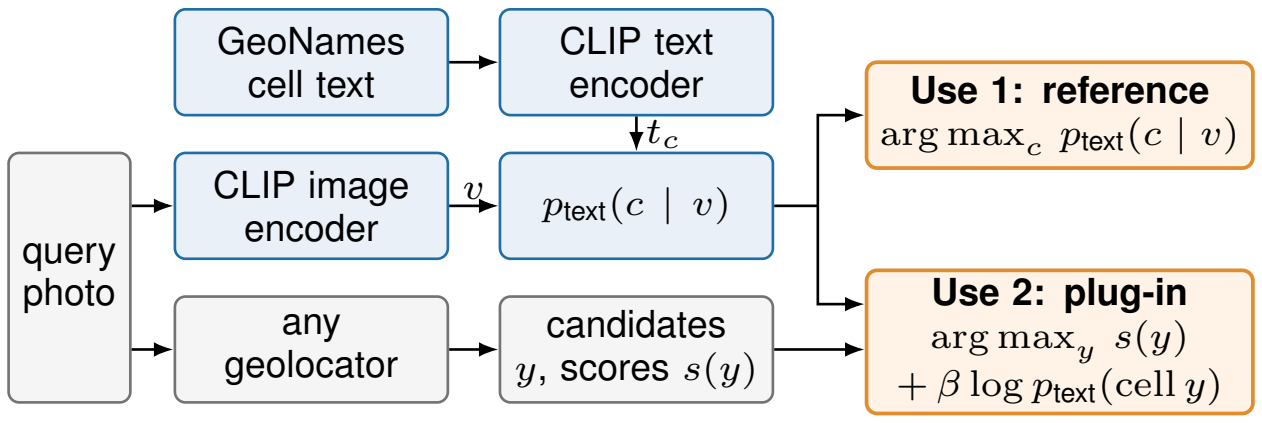
\begin{figure}[t]
\centering
\begin{tikzpicture}[
  font=\sffamily\scriptsize,
  box/.style={draw, rounded corners=2pt, align=center, inner sep=1.5pt, line width=0.5pt, minimum height=7mm},
  txt/.style={box, draw=RoyalBlue!80!black, fill=RoyalBlue!7, text width=17mm},
  mdl/.style={box, draw=black!55, fill=black!4, text width=17mm},
  use/.style={box, draw=BurntOrange!90!black, fill=BurntOrange!9, line width=0.7pt, text width=24.5mm},
  arr/.style={-{Latex[length=1.3mm]}, line width=0.5pt},
]
\node[mdl, text width=7mm, minimum height=16.5mm] (img) at (0.4,0.475) {query\\photo};
\node[txt] (gn)   at (2.0,1.9)   {GeoNames\\cell text};
\node[txt] (tenc) at (4.15,1.9)  {CLIP text\\encoder};
\node[txt] (ienc) at (2.0,0.95)  {CLIP image\\encoder};
\node[txt] (pt)   at (4.15,0.95) {$\ptext(c\mid v)$};
\node[mdl] (geo)  at (2.0,0)     {any\\geolocator};
\node[mdl] (cand) at (4.15,0)    {candidates\\$y$, scores $s(y)$};
\node[use] (ref)  at (6.95,1.55)  {\textbf{Use 1: reference}\\$\argmax_c\, \ptext(c\mid v)$};
\node[use] (fus)  at (6.95,0.05)  {\textbf{Use 2: plug-in}\\$\argmax_y\, s(y)$\\$+\,\beta\log\ptext(\mathrm{cell}\,y)$};
\draw[arr] (gn) -- (tenc);
\draw[arr] (tenc) -- node[right, inner sep=1.5pt]{$t_c$} (pt);
\draw[arr] (img.east |- ienc) -- (ienc);
\draw[arr] (ienc) -- node[above, inner sep=1pt]{$v$} (pt);
\draw[arr] (img.east |- geo) -- (geo);
\draw[arr] (geo) -- (cand);
\coordinate (split) at (5.35,0.95);
\draw[line width=0.5pt] (pt.east) -- (split);
\draw[arr] (split) |- (ref.west);
\draw[arr] (split) |- ($(fus.west)+(0,0.25)$);
\draw[arr] (cand.east) -- (cand.east -| fus.west);
\end{tikzpicture}
\caption{\textbf{The \prior and its two uses.} GeoNames descriptions of every inhabited cell are encoded once with CLIP, without geotagged photos. Matching a photo's CLIP embedding against them gives $\ptext$ over cells. \emph{Use 1}: its best cell is a geotag-free reference for every geolocator (\cref{sec:trail,sec:coverage}). \emph{Use 2}: it re-scores the candidates a geolocator already proposes (\cref{sec:plugin}), with an optional confidence gate.}
\label{fig:method}
\end{figure}

\subsection{The \prior alone: a geotag-free reference}
Given a query image with CLIP embedding $v$, the \prior is a distribution over cells,
\begin{equation}
\ptext(c \mid v) \propto \exp\!\big(\langle v, t_c\rangle / T\big),
\label{eq:prior}
\end{equation}
optionally smoothed over neighboring cells with a bandwidth $h$ (km).
Used standalone with $h{=}100$\,km, it predicts the center of the most probable cell.
It uses no geotagged photos, since the cell descriptions come from a public gazetteer and CLIP was trained on web image--text pairs rather than coordinates. CLIP's training set is undisclosed and may contain captioned photos of the same places.
We use this prediction as the reference against which every geolocator is measured (\cref{sec:trail,sec:coverage}).
Because it predicts 71\,km cell centers, which lie at most about 50\,km from any point in the cell, the grid limits it at 25\,km and below  and we compare it with models at 200\,km and beyond.

\paragraph{Gap to the reference.}
We define a geolocator's \emph{gap} as its accuracy minus the accuracy of the geotag-free reference on the exact same photos.
To test whether the gap depends on training coverage, we regress each photo's binary outcome difference (model hit minus reference hit) on $\log_{10}(1+\text{coverage})$ with country fixed effects, ensuring cells are compared only within the same country, and resample photographers for inference.
We report the resulting slope in points per decade of coverage, that is, for a tenfold increase in training photographers.
Because accuracies near 0\% compress differences in points, we also fit the comparison in log-odds (logistic regression with separate country intercepts for model and reference) and compare models while holding the reference's outcome fixed.

\subsection{The \prior as a plug-in}
At inference time, each geolocator proposes a candidate set $\mathcal{C}$ (gallery points, retrieved and generated coordinates, ranked candidates, or top cells, \cref{tab:settings}), which we re-score as
\begin{equation}
\hat{y} = \argmax_{y \in \mathcal{C}} \; s_{\text{model}}(y) + \beta \log \ptext\big(\mathrm{cell}(y) \mid v\big),
\label{eq:fusion}
\end{equation}
where $s_{\text{model}}$ denotes the model's log-probability (GeoCLIP, OSV-5M), verification score (G3) or standardized reward (GeoRanker). A candidate outside every inhabited cell receives the photo's lowest prior value, $\min_c \log p_{\text{text}}(c \mid v)$.

The model keeps its own candidates and no text cells are added (\cref{tab:settings}), so the prior only re-ranks locations the model proposes (\cref{fig:method}). For GeoCLIP these include the 10,291 gallery points we add (\cref{sec:models}).
An optional confidence gate bypasses the prior when the base model is already highly certain, parameterized by a threshold on GeoCLIP's top gallery probability, candidate-sample agreement for GeoRanker, and maximum predicted probability for OSV-5M.

\subsection{Unified hyperparameter selection}
Each model is tuned over a compact grid covering $(\beta, T, h)$, an optional confidence gate, and for G3, the number of added text cells (the rule selects none, \cref{tab:settings}).
For every model we pick the configuration that maximizes accuracy at 200\,km on the \sparse validation half, subject to a ``no-harm'' constraint where accuracy may drop by at most 0.5 percentage points at 25\,km or 200\,km on the Im2GPS3k and OSV-5M validation halves.
This identical selection rule, objective, and constraint govern every model and ablation.
Tuning on the test half instead selects almost the same setting, and the gains hold on Dense-YFCC and YFCC4k, which never enter tuning (\cref{sec:supp_design}).
Re-running the selection on the final validation half changes only GeoCLIP's setting, with the same \sparse gain and the same 31 of 38 significant comparisons (\cref{sec:supp_settings}).
We test each fused model against the same model without the prior, on held-out data only, and apply the Holm--Bonferroni correction~\cite{holm1979simple} across the 38 primary comparisons (four models $\times$ five test sets $\times$ 200 and 750\,km, excluding GeoCLIP on YFCC4k).

\begin{figure*}[t]
\centering
\includegraphics[width=\linewidth]{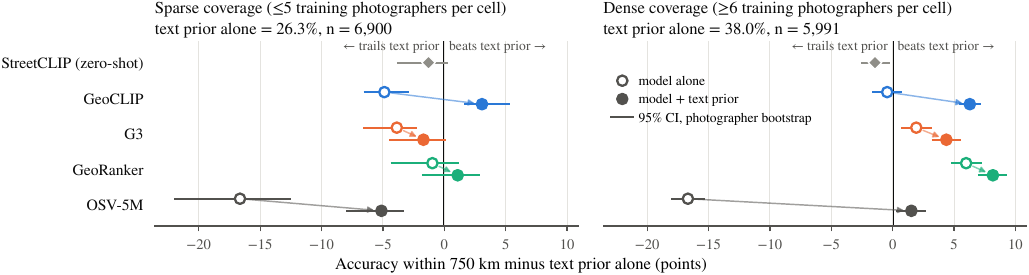}

\caption{\textbf{In sparse cells, no specialized geolocator beats a classifier that uses no geotagged photos.} Accuracy within 750\,km minus that of the \prior alone (zero line) on the \sparse test half ($\le$5 MP-16 training photographers per cell, $n{=}6{,}900$) and \dense ($\ge$6, $n{=}5{,}991$).}
\label{fig:trail}
\end{figure*}
\section{Results}
\label{sec:results}

\subsection{The \prior as a training-free adapter}
\label{sec:plugin}

\Cref{tab:main} evaluates every model with and without the \prior.
The same adapter, tuned with the same rule, improves all four families, with 31 of the 38 primary comparisons statistically significant after Holm correction, and no model is significantly worse at 200\,km or beyond on any set. 
Gains are larger at 750 km than at 200 km for every model and test set.
On \sparse at 750 \,km, the prior adds +8.0 points for GeoCLIP (21.4\% to 29.4\%, the best result on that set) and +11.5 for OSV-5M.

The retrieval-based methods, which can only re-rank their own neighbors and zero-shot candidates, gain more modestly (up to +2.3 at 200\,km and +4.1 at 750\,km), yet the best result in every column of \cref{tab:main} uses the prior.
OSV-5M gains +11.5 to +24.3 at 750\,km on the out-of-domain Flickr sets, where its base accuracy is near its floor, and +3.9 on its own street-view domain.

The only significant losses are at 25\,km on \dense for G3 and GeoRanker (-0.8 each), where the 71\,km prior occasionally moves a correct city-level answer to a neighboring cell (\cref{tab:supp_main}).

These gains do not depend on a specific checkpoint. For GeoCLIP retrained on our masked MP-16 (Arms A and B, three seeds each), the prior adds +3.3 to +5.3 at 750\,km on \sparse and is significant in every run. 
Nor is the benefit restricted to sparse regions. Retrained without YFCC4k's own photos, the Arms can also be evaluated on YFCC4k, where the prior adds +1.8 to +2.9 (\cref{sec:supp_addit_res}). The gain's within-country slope with coverage is near zero for the MP-16 models (at most 0.5 points per decade, \cref{tab:supp_slopes}), so the prior raises accuracy by a similar amount at every coverage level and leaves the dependence on coverage intact.

Finally, image-independent priors that favor populous or well-photographed cells (GeoNames population or MP-16 photographers per cell, fused and tuned the same way) yield no benefit. The rule keeps $\beta{=}0$ for GeoCLIP, G3 and GeoRanker, and OSV-5M changes by at most 0.07 points (\cref{tab:ablation}). The gain comes from matching photos to place names, not from moving predictions toward populated areas. A label-shift correction such as logit adjustment~\cite{menon2020long} would not explain this, since the prior also gains on \dense, Im2GPS3k and YFCC4k, whose photos come from well-covered cells.

\begin{table*}[t]
\centering\small
\setlength{\tabcolsep}{4.2pt}
\begin{adjustbox}{max width=\linewidth}
\begin{tabular}{lrrrrrrrrrr}
\toprule
 & \multicolumn{2}{c}{Sparse-YFCC} & \multicolumn{2}{c}{Dense-YFCC} & \multicolumn{2}{c}{Im2GPS3k} & \multicolumn{2}{c}{YFCC4k} & \multicolumn{2}{c}{OSV-5M} \\
\cmidrule(lr){2-3} \cmidrule(lr){4-5} \cmidrule(lr){6-7} \cmidrule(lr){8-9} \cmidrule(lr){10-11}
Model & 200\,km & 750\,km & 200\,km & 750\,km & 200\,km & 750\,km & 200\,km & 750\,km & 200\,km & 750\,km \\
\midrule
GeoCLIP~\cite{geoclip} & 4.8 & 21.4 & 21.4 & 37.5 & 45.7 & 64.2 & -- & -- & 13.2 & 41.7 \\
\rowcolor{LGray} \quad + text prior & \textbf{6.7} & \textbf{29.4} & 24.3 & \underline{44.2} & 49.1 & 68.5 & -- & -- & 17.9 & 49.6 \\
G3~\cite{jia2024g3} & 4.8 & 22.4 & 23.8 & 39.9 & 50.6 & 68.7 & 34.6 & 56.4 & 12.6 & 40.4 \\
\rowcolor{LGray} \quad + text prior & 5.2 & 24.6 & 24.4 & 42.3 & 52.2 & 70.8 & 36.9 & \underline{60.1} & 14.2 & 44.5 \\
GeoRanker~\cite{jia2025georanker} & 5.4 & 25.3 & \underline{26.7} & 43.9 & \underline{57.6} & \underline{73.8} & \underline{37.5} & \underline{60.1} & 16.6 & 47.0 \\
\rowcolor{LGray} \quad + text prior & \underline{6.0} & \underline{27.4} & \textbf{27.3} & \textbf{46.1} & \textbf{57.8} & \textbf{74.2} & \textbf{38.9} & \textbf{62.5} & 17.7 & 48.9 \\
OSV-5M~\cite{astruc2024openstreetview} & 1.3 & 9.7 & 8.8 & 21.3 & 26.0 & 42.7 & 12.6 & 29.4 & \underline{47.5} & 66.0 \\
\rowcolor{LGray} \quad + text prior & 3.1 & 21.2 & 18.2 & 39.5 & 41.8 & 63.9 & 28.0 & 53.7 & \textbf{48.5} & \textbf{69.9} \\
\midrule
Text prior alone & 5.7 & 26.3 & 16.3 & 38.0 & 36.3 & 60.2 & 28.0 & 51.9 & 14.6 & 47.0 \\
\bottomrule
\end{tabular}
\end{adjustbox}
\caption{\textbf{The text prior as a plug-in.} Accuracy (\% within 200 and 750\,km) alone and with the text prior, best per column in bold. After Holm correction, 31 of the 38 gains are significant (paired bootstrap over photographers, or sequences for OSV-5M) and none is significantly worse. Not significant are G3 at 200\,km (\sparse, \dense, Im2GPS3k), GeoRanker at 200\,km (Dense-YFCC, Im2GPS3k) and 750\,km (Im2GPS3k), and OSV-5M at 200\,km (OSV-5M). Test halves, except \dense and YFCC4k (all photos). Both GeoCLIP rows use 10,291 added gallery points, which by themselves change accuracy at 750\,km on \sparse by only +0.5 (\cref{sec:supp_design}). GeoCLIP is not evaluated on YFCC4k, 9.7\% of whose photos are in its training set. G3 and GeoRanker retrieve without YFCC4k photographers, but their weights were trained on MP-16. 25 and 2500\,km in \cref{tab:supp_main}.}
\label{tab:main}
\end{table*}

\subsection{Against generalist MLLMs}
\label{sec:mllm}
rming the 72B model by 15--16 points in the three low-coverage groups.

\Cref{tab:mllm} compares zero-shot open MLLMs with the specialized models on a coverage-stratified sample of test-half photos (one photo per photographer, 68--79 per group). Per-group CIs are about $\pm$10--13 points, so we compare pooled groups. Pooled over the three low-coverage groups ($n{=}217$), Qwen2.5-VL-72B~\cite{bai2025qwen25vltechnicalreport} places 30.4\% of photos within 750\,km, 8.3 points below the text prior alone (95\% CI [$-$15.1, $-$1.4]). On well-covered photos (Dense 101+ and Im2GPS3k, $n{=}153$) it is 10.5 points above the prior ([+2.6, +18.3]). Open MLLMs thus follow the same pattern as the specialized geolocators. They trail the prior where MP-16 coverage is low and pass it where coverage is high. GeoCLIP with the prior reaches 44.2\% in the low-coverage pool, 13.8 points above the 72B model ([+6.5, +21.0]). The prior adds 7.4 points to the 72B model there ([+3.2, +11.7], fusion in \cref{sec:supp_models}), which brings it to 37.8\%, level with the prior alone (38.7\%). On well-covered photos it adds 0.7.

A closed frontier model, Gemini 3.8 Flash, is far above every other method in both pools (64.4\% vs 40.9\% for the text prior on the 149 sparse test-half photos at 750 km), and the prior adds nothing to it where coverage is low (-0.5 points). Its training data is undisclosed, and our test photos are public, geotagged Flickr images, so it may have seen them during training~\cite{song2025textimagesleakedsystematic,NEURIPS2024_5ab6f836,li2024membershipinferenceattackslarge,li-etal-2026-pixels-places}. We therefore report it separately (\cref{sec:supp_gemini}).

\begin{table}[t]
\centering\small
\setlength{\tabcolsep}{3.2pt}
\begin{adjustbox}{max width=\linewidth}
\begin{tabular}{lrrrrr}
\toprule
 & Sparse 0 & Sparse 1--5 & Dense 6--20 & Dense 101+ & Im2GPS3k \\
\midrule
Text prior alone & 32.9 & 48.1 & 33.8 & 37.3 & 62.8 \\
\rowcolor{LGray}Qwen3-VL-8B & 22.9 & 32.9 & 23.5 & 50.7 & 70.5 \\
Qwen3-VL-32B & 25.7 & 29.1 & 25.0 & 37.3 & 66.7 \\
\rowcolor{LGray}Qwen2.5-VL-72B & 24.3 & 39.2 & 26.5 & 49.3 & 71.8 \\
Qwen2.5-VL-72B\,+\,prior & 31.4 & 46.8 & 33.8 & 46.7 & 75.6 \\
\midrule
\rowcolor{LGray}StreetCLIP hier. & 25.7 & 43.0 & 32.4 & 40.0 & 66.7 \\
\midrule
GeoCLIP & 17.1 & 43.0 & 35.3 & 48.0 & 75.6 \\
\rowcolor{LGray}G3 & 25.7 & 40.5 & 27.9 & 49.3 & 74.4 \\
GeoRanker & 27.1 & 46.8 & 27.9 & 52.0 & 75.6 \\
\rowcolor{LGray}GeoCLIP\,+\,prior & 34.3 & 53.2 & 44.1 & 49.3 & 74.4 \\
GeoRanker\,+\,prior & 24.3 & 48.1 & 38.2 & 53.3 & 79.5 \\
\bottomrule
\end{tabular}
\end{adjustbox}
\caption{\textbf{Generalist MLLMs are coverage-bound too.} Accuracy (\% within 750\,km) on the test-half photos of a coverage-stratified set, with one photo per photographer and 70, 79, 68, 75 and 78 photos in the five groups (grouped by MP-16 training photographers in the cell). Open MLLMs are zero-shot and take the most-agreed of 5 samples. Per-group 95\% CIs are about $\pm$10--13 points, so the text compares pooled groups.}
\label{tab:mllm}
\end{table}

\subsection{Why it helps: where photos are scarce, models trail the \prior}
\label{sec:trail}

To understand why the \prior helps, \cref{fig:trail} compares every base model with the \prior used alone at 750\,km (all five test sets in \cref{tab:textalone}). At 200\,km the sparse gaps are smaller and significant only for OSV-5M (\cref{tab:textalone200}). The pattern holds on the 5,529 test photos whose cells are also sparse in full MP-16, and on the 1,000 in cells that full MP-16 leaves empty, the text prior alone beats every base model (\cref{sec:supp_addit_res}).

On \sparse, no geolocator significantly outperforms the \prior alone.
GeoCLIP is 4.9 points below (95\% CI [$-$6.6, $-$2.9]), G3 3.9 ([$-$6.6, $-$2.2]) and OSV-5M 16.6 ([$-$22.0, $-$12.5]), while GeoRanker ties ($-$1.0, [$-$4.4, +1.2]).
On the benchmarks well covered by MP-16, the picture reverses. G3 and GeoRanker surpass the \prior by +1.9 to +13.6 points on \dense, Im2GPS3k, and YFCC4k, and GeoCLIP by +4.0 on Im2GPS3k, while tying on \dense.

StreetCLIP's hierarchical zero-shot classifier is never significantly above the text prior at 200 or 750 km and is significantly below it in four of ten comparisons, by 1.1 to 2.8 points (\cref{tab:textalone,tab:textalone200}). It wins only at 25\,km because it predicts city coordinates. The text prior is, therefore, close to an existing zero-shot classifier, not far above it.

With the \prior (filled markers in \cref{fig:trail}), GeoCLIP surpasses the \prior on every evaluated set.
G3 and GeoRanker with the prior tie it on \sparse because they can only re-rank retrieved neighbors and zero-shot candidates, which often miss sparse regions entirely, whereas GeoCLIP's gallery contains a point in every inhabited cell.

\subsection{Models pull ahead as training coverage grows}
\label{sec:coverage}

Every method is more accurate in well-photographed places, including the \prior (+7.4 points per decade of photographers at 200\,km) and OSV-5M (+5.7), neither of which uses MP-16.
Coverage, therefore, also reflects how well known and how visually recognizable a place is, and web image--text corpora over-represent wealthy countries~\cite{basu2026imagescomefromanalyzing}.
To isolate the effect of training data, we pool all 13,654 Flickr test photos (\cref{sec:supp_addit_res}) in 9 coverage bins and model each geolocator's \emph{gap} to the \prior within the country.

\begin{figure*}[t]
\centering
\includegraphics[width=0.95\linewidth]{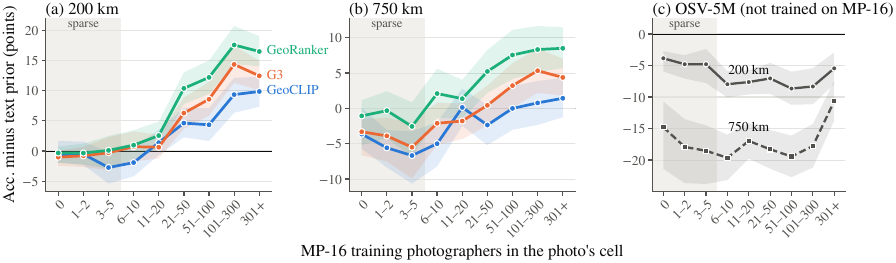}
\caption{\textbf{In points, the gap to the text prior grows with MP-16 coverage for the MP-16 models but not for OSV-5M.} Accuracy minus that of the \prior alone, by the number of MP-16 training photographers in the photo's cell ($n{=}13{,}654$ Flickr test photos, \cref{sec:supp_addit_res}). (a) 200\,km and (b) 750\,km for GeoCLIP, G3 and GeoRanker, and (c) OSV-5M, trained only on street view, at both distances. Bands show 95\% photographer-bootstrap CIs, and the shaded region marks sparse bins ($\leq$5 photographers). In log-odds, OSV-5M's gap rises as fast as GeoRanker's.}
\label{fig:coverage}
\end{figure*}

\Cref{fig:coverage} and \cref{tab:slopes} present the results for the three MP-16 models, and the gap grows by +4.0 (GeoCLIP), +5.8 (G3) and +7.5 (GeoRanker) points per decade at 200\,km, and by +1.5 to +3.5 at 750\,km.
OSV-5M, trained on street view without MP-16, does not gain on the \prior in points ($-$1.7 at 200\,km).
At 200\,km, all three MP-16 models cross above the \prior at roughly 6--20 photographers per cell.
At 750\,km GeoRanker crosses at 6--10 and G3 at 21--50, whereas GeoCLIP stays within $\pm$1.5 points of the \prior even in the best-covered bins.

The trend also holds in points with StreetCLIP, trained on street view, as the reference (though not in log-odds), and for G3 and GeoRanker on OSV-5M street view (\cref{sec:supp_addit_res}).

\textbf{Scale.} In log-odds (\cref{tab:slopes}), the gap still grows for all three MP-16 models (+0.22 to +0.35 per decade at 200\,km), confirming that the trend is not a floor effect. However, OSV-5M, which starts at 1.3\% on \sparse, now rises as fast (+0.35). The observational data, therefore, cannot separate training photos from place familiarity.

\begin{table}[t]
\centering\small
\setlength{\tabcolsep}{3.8pt}
\begin{tabular}{lrrr}
\toprule
 & \multicolumn{2}{c}{Points / 10$\times$} & Log-odds / 10$\times$ \\
\cmidrule(lr){2-3} \cmidrule(lr){4-4}
Model & 200\,km & 750\,km & 200\,km \\
\midrule
OSV-5M & \textminus1.7 {\footnotesize[\textminus2.6, \textminus0.5]} & 0.0 {\footnotesize(n.s.)} & +0.35 {\footnotesize[0.22, 0.49]} \\
\rowcolor{LGray}GeoCLIP & +4.0 {\footnotesize[3.2, 5.0]} & +1.5 {\footnotesize[0.2, 2.6]} & +0.22 {\footnotesize[0.12, 0.32]} \\
G3 & +5.8 {\footnotesize[5.0, 7.1]} & +3.3 {\footnotesize[2.1, 5.1]} & +0.30 {\footnotesize[0.22, 0.42]} \\
\rowcolor{LGray}GeoRanker & +7.5 {\footnotesize[6.5, 8.8]} & +3.5 {\footnotesize[2.1, 5.7]} & +0.35 {\footnotesize[0.26, 0.49]} \\
\bottomrule
\end{tabular}
\caption{\textbf{In points, the gap to the text prior grows with training coverage only for the MP-16 models.} Values show the within-country change in accuracy over the \prior per tenfold increase in MP-16 training photographers ($n{=}13{,}654$ Flickr test photos, with 95\% photographer-bootstrap CIs in brackets and Holm $p \leq 0.006$ for every 200 km slope, in points and in log-odds). OSV-5M is a control not trained on MP-16, while G3 and GeoRanker use MP-16 as their retrieval database.}
\label{tab:slopes}
\end{table}

\subsection{Adding photos where they are missing}
\label{sec:intervention}

A within-country trend remains correlational. We therefore intervene on coverage directly, without retraining. We add 57,587 YFCC photos selected from sparse cells (88.8\% lie in cells with 0--5 MP-16 photographers under our final count, against 3.1\% of a random sample) to the retrieval database of G3 and GeoRanker (+B), and, as a control, 64,824 random YFCC photos (+C). Test photographers are excluded from both. With +B, a top-15 neighbor within 25\,km of the ground truth appears for 6.8\% of \sparse photos instead of 1.5\% (1.7\% with +C), and the top retrieved neighbor is an added photo for 24\% of queries with +B and 7\% with +C.

\Cref{tab:intervention} shows that targeted photos raise accuracy at every scale. GeoRanker improves by +2.5, +3.0 and +2.1 points at 25, 200 and 750\,km (from 0.5\% to 2.9\% at 25\,km and from 5.4\% to 8.4\% at 200\,km), and G3 by +1.4 to +1.8 points. The gain sits in the cells that received photos (GeoRanker +3.4, +4.1 and +2.7 at 25, 200 and 750\,km, G3 +2.2 at 200\,km) and is absent elsewhere (at most +0.5, not significant). Random photos change nothing for either model, including in the cells the targeted photos reached, so what drives performance is coverage rather than database size. Removing test photos with a near-identical added neighbor changes both results by at most 0.1 points.

Retraining GeoCLIP on the same targeted photos (\emph{Arm A} $\to$ \emph{Arm B}, 3 seeds) raises accuracy by +1.8 to +2.0 points at 200\,km but only +0.4 to +0.5 at 25\,km.

\Cref{tab:intervention}b compares the two interventions on GeoRanker. At 25 and 200\,km the added photos outperform the prior and take over its role. On the +B database the prior adds nothing at 200\,km and costs 0.7 points at 25\,km. At 750\,km the prior alone matches the photos (+0.0) and still adds +1.5 on top of them (28.9\%, the best combination). Text substitutes for photos at country scale and complements them there.

\begin{table}[t]
\centering\small
\setlength{\tabcolsep}{3.4pt}
\textbf{(a)} Change in accuracy from adding photos (points)\\[3pt]
\begin{adjustbox}{max width=\linewidth}
\begin{tabular}{llrrrrr}
\toprule
 & & \multicolumn{3}{c}{All test photos} & \multicolumn{2}{c}{200\,km, by cell} \\
\cmidrule(lr){3-5} \cmidrule(lr){6-7}
Model & Added photos & 25\,km & 200\,km & 750\,km & +B cells & other \\
\midrule
G3 & targeted (+B) & +1.41$^*$ & +1.61$^*$ & +1.75$^*$ & +2.24$^*$ & +0.00 \\
 & random (+C) & +0.03 & +0.09 & -0.01 & -0.08 & -0.10 \\
\midrule
GeoRanker & targeted (+B) & +2.46$^*$ & +2.99$^*$ & +2.07$^*$ & +4.08$^*$ & +0.21 \\
 & random (+C) & +0.09 & -0.03 & +0.13 & +0.04 & -0.21 \\
\bottomrule
\end{tabular}
\end{adjustbox}

\vspace{7pt}
\textbf{(b)} GeoRanker accuracy (\%) alone and with the text prior\\[3pt]
\begin{tabular}{lrrrrrr}
\toprule
 & \multicolumn{2}{c}{25\,km} & \multicolumn{2}{c}{200\,km} & \multicolumn{2}{c}{750\,km} \\
\cmidrule(lr){2-3} \cmidrule(lr){4-5} \cmidrule(lr){6-7}
Database & alone & +prior & alone & +prior & alone & +prior \\
\midrule
Base & 0.5 & 0.3 & 5.4 & 6.0$^*$ & 25.3 & 27.4$^*$ \\
+B & 2.9 & 2.2$^*$ & 8.4 & 8.2 & 27.4 & 28.9$^*$ \\
\bottomrule
\end{tabular}
\caption{\textbf{Adding photos to the retrieval database} (no retraining), \sparse test half ($n{=}6{,}900$). +B adds 57,587 photos from sparse cells (88.8\% of them in cells with 0--5 photographers, against 3.1\% for +C) and +C adds 64,824 random YFCC photos. Test photographers are excluded from both. (a) ``+B cells'' are the 4,951 test photos whose cell received +B photos, the same split for both databases. $^*$ marks a change whose 95\% photographer-bootstrap CI excludes 0 (uncorrected), from the base database in (a) and from \emph{alone} in (b).}
\label{tab:intervention}
\end{table}

\section{Analysis}
\label{sec:analysis}

\subsection{Which text carries the gain}
\label{sec:ablation}

We rebuild the prior from one kind of description at a time, and from descriptions shuffled across cells of the same country, which keeps the country but breaks the link between place names and coordinates (\cref{tab:ablation}). Shuffling drops the text prior alone from 26.3\% to 15.4\% at 750\,km. True descriptions beat shuffled ones for all four models on \sparse (+0.7 to +3.2 points, all CIs above 0) and in all 19 model--set pairs (18 significant, \cref{tab:shuffle_other}).

\paragraph{Sparse-region errors start at the country.}
In sparse cells, every visual geolocator identifies the correct country less often than the standalone \prior (GeoCLIP 29.7\%, G3 28.3\%, GeoRanker 31.3\%, OSV-5M 12.5\%, against 36.4\%). However, on the subset of sparse photos that a model already places in the correct country, the MP-16 models are at least as accurate within 200\,km (15.0--15.8\% against 13.4\%, \cref{fig:country}).
In dense cells, visual models match the \prior's country accuracy (46--50\% vs 49\%), and substantially outperform it within the country (43--52\% vs 32\% at 200\,km given the correct country).
Thus, the \prior fixes countries for every model in sparse cells (+2.1 to +6.8 points, and +15.3 for OSV-5M).
For GeoCLIP, this is its whole sparse gain at 200\,km. Among queries that both versions place in the correct country, the prior adds nothing (+0.1 [$-$2.0, +2.0]).
At each model's own setting, country-only text gives 53\% of GeoCLIP's sparse gain at 750\,km, 47\% of G3's, 19\% of GeoRanker's (not significant) and 69\% of OSV-5M's.

\subsection{Memorization and benchmark leakage}
\label{sec:controls}\label{sec:leakage}

\textbf{Memorization.} OpenAI's CLIP training set is not public, so we check the largest open web crawl instead. Only 39 of the 6,900 \sparse test photos appear in Re-LAION-2B-en~\cite{relaion}, and on the other 6,861 the prior still adds +8.0 points for GeoCLIP and +2.2 for G3 at 750\,km. This cannot rule out that CLIP saw a photo through another source.
\textbf{Leakage.} Removing all YFCC4k photographers from G3's retrieval database lowers its YFCC4k accuracy at 25\,km from 26.9\% to 19.8\%. Exact duplicates explain only 1.1 of these 7.1 points, and the rest comes from the same photographer's other photos (Tab.~S9). Im2GPS3k shares no photo or photographer with our database.

\section{Limitations and societal impact}
\label{sec:limitations}

The prior helps at regional and country scale only. Within 25\,km, every method is below 1\% on \sparse, and only more photos help.
The causal evidence covers the two retrieval-based models. For GeoCLIP we only have retraining on the same photos.
G3 and GeoRanker run with a 1.0M-photo masked database and Qwen3-VL-8B, so absolute numbers are below the published ones, and a closed frontier MLLM, which we cannot audit for contamination, is outside our claims. \\

\textbf{Societal impact.} Better geolocation of personal photos can reveal where people live or travel~\cite{grainge2025assessing}. Our prior improves region and country estimates but not street or city ones, so it adds little at the scale that locates a home. Our splits list only YFCC100M photos whose geotags are already public.

\section{Conclusion}
\label{sec:conclusion}

A training-free \prior, built from a gazetteer and CLIP without geotagged training photos, improves every geolocator family we test under one tuning rule, and lets a contrastive geolocator match or exceed zero-shot open MLLMs up to 72B at country scale.
It works because, where photos are scarce, specialized geolocators do not beat place-name knowledge. They misplace the country more often than the prior, and their advantage appears only as training coverage grows. The prior does not replace photos. Photos added where they are missing help at every scale, and place names help at regional and country scale.
We suggest that geolocation results be reported by training coverage, against a geotag-free reference, on photographer-disjoint data.




{
    \small
    \bibliographystyle{ieeenat_fullname}
    \bibliography{main}
}

\appendix
\section*{Supplementary Material}
\crefalias{section}{appendix}
\setcounter{table}{0}\renewcommand{\thetable}{S\arabic{table}}
\setcounter{figure}{0}\renewcommand{\thefigure}{S\arabic{figure}}

\section{Selected settings}
\label{sec:supp_settings}

Our settings were selected before the final coverage count removed 579 photos from the \sparse validation half. Re-running the selection on the remaining 5,489 photos changes only GeoCLIP's setting, to $\beta{=}5$, $T{=}0.02$ and gate $q{=}0.7$. It gives the same \sparse gain at 750\,km (+8.0), a smaller gain on Im2GPS3k (+3.4 instead of +4.3), a larger one on OSV-5M (+8.3 instead of +7.9) and the same 31 of 38 significant comparisons.

\paragraph{Grid.} The grid has 282 latitude rings, each 71\,km ($0.64^\circ$) high and split into equal-longitude cells of about $71{\times}71$\,km$^2$, for 101,184 cells in total. A cell's center is its area midpoint, and 15,850 cells are inhabited.

\begin{table}[h]
\centering\small
\setlength{\tabcolsep}{3pt}
\begin{adjustbox}{max width=\linewidth}
\begin{tabular}{lccccl}
\toprule
Model & $\beta$ & $T$ & $h$ (km) & Gate & Candidates \\
\midrule
GeoCLIP & 2 & 0.01 & 100 & none$^a$ & gallery + 10,291 cells \\
G3 & 5 & 0.02 & 100 & -- & own (0 added cells) \\
GeoRanker & 0.5 & 0.01 & 100 & agree $\ge$0.4 & own \\
OSV-5M & 5 & 0.02 & 100 & $p_{\max}\ge$0.7 & top 256 cells \\
\bottomrule
\end{tabular}
\end{adjustbox}
\caption{Settings selected by the single tuning rule (\cref{sec:method}). Grids: GeoCLIP $\beta \in \{0, 1, 2, 3, 5, 8\}$, $T \in \{0.01, 0.02, 0.05\}$, $h \in \{0, 100\}$, gate $q \in \{\infty, 0.7, 0.5, 0.3, 0.2\}$; G3 $\beta \in \{0, 0.5, 1, 2, 3, 5, 8\}$, $T \in \{0.02, 0.05\}$, $h \in \{0, 100\}$, added cells $\in \{0, 3, 10, 20\}$; GeoRanker $\beta \in \{0, 0.5, 1, 2, 3, 5, 8\}$, $T \in \{0.01, 0.02, 0.05\}$, $h \in \{0, 100\}$, agreement gate $\in \{\infty, 0.4, 0.6, 0.8, 1.0\}$; OSV-5M $\beta \in \{0, 0.25, 0.5, 1, 2, 3, 5, 8, 12, 20, \infty\}$, $T \in \{0.01, 0.02, 0.05\}$, $h \in \{0, 100\}$, $p_{\max}$ gate $\in \{\infty, 0.7, 0.5, 0.3, 0.2, 0.1\}$. $^a$A gate of $q{=}0.7$ was selected but changes no prediction.}
\label{tab:settings}
\end{table}

\section{Geolocator and test-set details}
\label{sec:supp_models}
\textbf{GeoCLIP}: the released model is trained on full MP-16; its 100k-point GPS gallery is extended with one point in each inhabited cell it misses (10,291 points), so that every inhabited cell can be predicted. Arms A and B retrain its heads on our photographer-masked MP-16 copy, without and with YFCC photos from cells with 0--5 MP-16 photographers (3 seeds each).
\textbf{G3}: released checkpoint; retrieval database of 1,015,255 photographer-masked MP-16 photos instead of MP16-Pro (4.12M); Qwen3-VL-8B in place of GPT-4V, with G3's prompts and 5 samples per prompt; the prior enters at the verification step.
\textbf{GeoRanker}: released Qwen2-VL-7B reward model (LoRA), scoring the top-10 neighbors from the same database (with MP16-Pro place text and neighbor images) and 5 Qwen3-VL-8B zero-shot answers; the fusion uses the standardized reward.
\textbf{OSV-5M baseline}: released CLIP backbone with a hybrid head over 11,399 quadtree cells, trained only on OSV-5M; the fusion is over its top 256 cells.
\textbf{Reproduction check} (Im2GPS3k test half): GeoRanker 41.9 / 57.6 / 73.8 at 25 / 200 / 750\,km against G3 36.5 / 50.6 / 68.7, the published ordering.

\paragraph{Open MLLMs with the prior.} We take the five sampled answers of the MLLM as candidates, score each by the log share of samples within 25\,km of it, and apply Eq.~(2) with $\beta \in \{0, 0.25, 0.5, 1, 2, 3, 5, 8, \infty\}$ and a $p_{\max}$ gate $\in \{\infty, 0.8, 0.6, 0.4\}$. Both are selected by the same rule on the validation-half photos of the stratified set, using only the Im2GPS3k constraint because the set has no OSV-5M photos. For Qwen2.5-VL-72B the rule selects $\beta{=}8$. Of the dense tiers, the set uses the lowest and the highest (6--20 and 101+). \cref{tab:mllm200} gives accuracy at 200 km.

\paragraph{Dense-YFCC.} Within each coverage tier, a photo is drawn with probability proportional to its country's share of \sparse divided by that country's share among the tier's candidates. If a tier runs out of photos from the countries of \sparse, the rest are drawn uniformly. Each photographer contributes at most three photos and at most one per cell. The country mix overlaps that of \sparse by 60\%, 68\% and 59\% in the 6--20, 21--100 and 101+ tiers, and 9 failed downloads leave 5,991 of the 6,000 photos.

\section{Tuning, encoder and candidate checks}
\label{sec:supp_design}
\paragraph{Selection.}
The tuning rule uses the \sparse validation half; tuning on the test half instead selects almost the same setting, and the gains hold on sets that never enter the objective (\dense, YFCC4k).
For GeoCLIP, OSV-5M's no-harm constraint does not bind; the Im2GPS3k constraint rejects sharper settings that gain slightly more on \sparse but cost up to 2.5 points at 25\,km on Im2GPS3k.

\paragraph{Encoder and candidates.}
CLIP ViT-L/14-336 improves on L/14 by +2.6 points at 750\,km on \sparse; StreetCLIP's geo-finetuned weights, initialized from the same checkpoint, add nothing further.
GeoCLIP needs the added gallery points to reach empty cells (its accuracy ceiling at 200\,km in photo-less cells rises from 81\% to 99\%) but the points alone change accuracy by only +0.5 at 750\,km on \sparse (not significant) and cost 0.8 on Im2GPS3k.
For OSV-5M, fusion over its top cells beats a hard switch to the \prior on four of five sets, and widening the candidate list from 256 to 2,048 cells changes the gain by at most 0.9 points.
For G3, adding text-selected cells as extra candidates lifts it above the \prior on \sparse (about +1.3 to +1.7) but costs 7 to 10 points at 25\,km on Im2GPS3k; a label-free gate based on retrieval similarity, meant to add cells only where coverage is low, does not identify those photos (test AUROC 0.44--0.47 on \sparse), so the method keeps each model's own candidates.

\section{Additional results}
\label{sec:supp_addit_res}

\begin{figure*}
\centering
\IfFileExists{fig/fig_scarcity_map.pdf}{\includegraphics[width=\linewidth]{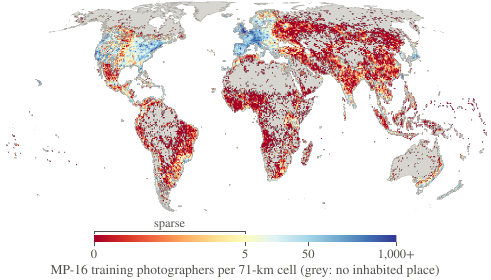}}{\pendingbox{0.9\linewidth}{Full scarcity map with one small map per test set (\texttt{fig\_scarcity\_map.py} without \texttt{--no-set-maps}).}}
\caption{\textbf{Where geotagged training photos are scarce} (full-resolution version of Fig.~1). MP-16 training photographers in each inhabited 71-km cell, on a log scale. Grey: cells without a GeoNames populated place, which we treat as uninhabited.}
\label{fig:supp_map}
\end{figure*}

\sparse candidates were drawn with an earlier coverage count. The 1,342 whose cell has more than five photographers under the final 71\,km count (9.8\%: 10.0\% of the test half, 9.5\% of the validation half) are left out of \sparse but kept in the coverage analysis, where every photo is binned by its own cell. The analysis therefore uses 13,654 Flickr test photos: the 6,900 \sparse test photos, these 763, and the 5,991 \dense photos. \cref{fig:supp_map} shows MP-16 coverage at full resolution.

\paragraph{Coverage in full MP-16.}
Counting coverage in full MP-16, the training set of the released checkpoints, instead of our copy changes no slope in \cref{tab:slopes} by more than 0.12 points per decade: at 200\,km, GeoCLIP +4.1, G3 +5.7, GeoRanker +7.4 and OSV-5M $-$1.8; at 750\,km, +1.6 [0.3, 2.6], +3.2, +3.6 and $-$0.1 (n.s.).
Of the 6,900 \sparse test photos, 5,529 lie in cells that also have at most five photographers in full MP-16, and 1,000 in cells that full MP-16 leaves empty.
On the 5,529, the pattern of \cref{fig:trail} holds at 750\,km: GeoCLIP ($-$4.6 [$-$6.4, $-$2.0]), G3 ($-$3.8 [$-$6.8, $-$2.1]) and OSV-5M ($-$15.9 [$-$22.0, $-$12.0]) are below the \prior alone, and GeoRanker ties ($-$1.0 [$-$4.5, +1.2]).
On the 1,000, the \prior alone (18.9\%) is significantly above every model, by 7.1 [2.1, 11.1] points for GeoCLIP, 6.0 [3.6, 12.6] for G3, 4.6 [1.5, 13.8] for GeoRanker and 14.9 [10.6, 27.0] for OSV-5M.
The prior's gain at 750\,km is significant in 7 of these 8 subset--model pairs; the exception is G3 on the 1,000 (+1.9 [$-$0.2, +3.7]).
With the prior, GeoCLIP passes the \prior alone on the 5,529 (+2.8 [1.3, 5.5]) but not on the 1,000 ($-$1.2 [$-$4.5, +4.0]), where G3, GeoRanker and OSV-5M with the prior remain significantly below it.

\paragraph{Arms on YFCC4k.}
The Arms' training copy contains none of the 4,535 YFCC4k test images but holds 74,024 other photos by 2,319 of the 3,480 YFCC4k photographers (Arm B: 87,794 by 2,457, including 13,770 among its added photos). This can raise the Arms' own YFCC4k accuracy; the prior's gain of +1.8 to +2.9 at 750\,km, significant in all six runs, is measured on top of the same Arm.

\paragraph{Photographers seen by the released checkpoints.}
No \sparse photographer is in our MP-16 copy or retrieval database, but 569 of the 777 test-half photographers (3,488 photos) have other photos in full MP-16, which the released GeoCLIP, G3 and GeoRanker checkpoints were trained on.
On the 3,412 test photos by the other 208 photographers, no model is significantly above the \prior alone at 750\,km (GeoCLIP $-$4.7 [$-$7.3, $-$0.3], G3 $-$2.3 [$-$7.2, $-$0.6], GeoRanker +1.2 [$-$5.1, +3.1], OSV-5M $-$13.3 [$-$24.4, $-$9.5]).
The prior's gain stays significant for every model, at 750\,km (+7.4, +2.6, +2.2 and +9.9 for GeoCLIP, G3, GeoRanker and OSV-5M) and at 200\,km (+1.6, +0.8, +1.0 and +1.4).

\paragraph{Photographer-macro averages.}
Weighting every photographer equally instead of every photo raises all accuracies (the \prior alone reaches 31.9\% instead of 26.3\% at 750\,km on \sparse) but leaves the 750\,km conclusions unchanged.
GeoCLIP ($-$2.9 [$-$5.4, $-$0.4]), G3 ($-$4.4 [$-$6.6, $-$2.1]) and OSV-5M ($-$18.6 [$-$21.0, $-$16.2]) remain significantly below the \prior alone, GeoRanker ties ($-$1.4 [$-$3.8, +0.9]), and the prior's gain is significant for all four models (+8.9, +2.5, +2.7 and +15.7), also on the 5,529 and the 3,412 photos above.
At 200\,km the macro gains are significant for GeoCLIP (+2.50) and OSV-5M (+2.06) but not for G3 (+0.45) or GeoRanker (+0.39); photo-weighted, GeoRanker's 200\,km gain on \sparse is significant (\cref{tab:main}).

\paragraph{StreetCLIP as the reference.}
Using StreetCLIP's hierarchical zero-shot classifier instead of the \prior as the reference lowers every slope in \cref{tab:slopes} by the same amount (2.3--2.4 points per decade at 200\,km, 1.2--1.3 at 750\,km), because StreetCLIP itself rises faster with coverage than the \prior.
At 200\,km the three MP-16 models still gain on the reference (GeoCLIP +1.7 [0.7, 2.5], G3 +3.5 [2.6, 4.4], GeoRanker +5.1 [4.2, 6.2]) while OSV-5M does not ($-$4.1 [$-$4.9, $-$3.1]), and with StreetCLIP's outcome held fixed each MP-16 model rises more than OSV-5M (+3.6 [2.6, 4.4], +5.4 [4.5, 6.2] and +7.1 [6.2, 8.1]).
At 750\,km G3 (+2.0 [1.0, 3.2]) and GeoRanker (+2.3 [1.1, 3.9]) stay significant and GeoCLIP does not (+0.2 [$-$1.6, +1.4]).
In log-odds the trend does not separate the MP-16 models from the control: no slope is significant at 200\,km, and at 750\,km OSV-5M (+0.10) rises at least as fast as G3 (+0.09) and GeoRanker (+0.08).
These are secondary comparisons with uncorrected CIs.

\paragraph{Street view.}
On the OSV-5M test half, with coverage still counted in MP-16 photographers, the gap to the \prior grows for G3 (+3.1 and +3.0 points per decade at 200 and 750\,km) and GeoRanker (+6.2 and +2.7), whose retrieval database is MP-16, but not for GeoCLIP (+0.4 and $-$1.5, n.s.) or OSV-5M ($-$0.4, n.s., and $-$3.0) (\cref{tab:supp_slopes}, left).

\begin{table*}[t]
\centering\small
\setlength{\tabcolsep}{4.2pt}
\begin{adjustbox}{max width=\linewidth}
\begin{tabular}{lrrrrrrrrrr}
\toprule
 & \multicolumn{2}{c}{GeoCLIP} & \multicolumn{2}{c}{G3} & \multicolumn{2}{c}{GeoRanker} & \multicolumn{2}{c}{OSV-5M} & \multicolumn{2}{c}{Text prior alone} \\
\cmidrule(lr){2-3} \cmidrule(lr){4-5} \cmidrule(lr){6-7} \cmidrule(lr){8-9} \cmidrule(lr){10-11}
Prompt source & 200\,km & 750\,km & 200\,km & 750\,km & 200\,km & 750\,km & 200\,km & 750\,km & 200\,km & 750\,km \\
\midrule
All prompts (method) & +1.9$^*$ & +8.0$^*$ & +0.4 & +2.2$^*$ & +0.7$^*$ & +2.1$^*$ & +1.8$^*$ & +11.5$^*$ & 5.7 & 26.3 \\
Places only & +2.7$^*$ & +8.4$^*$ & +0.5 & +2.5$^*$ & +0.8$^*$ & +2.7$^*$ & +2.1$^*$ & +11.7$^*$ & 6.3 & 26.8 \\
Admin region only & +2.0$^*$ & +6.9$^*$ & +0.2 & +1.0$^*$ & +0.6$^*$ & +1.8$^*$ & +1.9$^*$ & +11.4$^*$ & 5.4 & 26.0 \\
Features + country & +1.7$^*$ & +7.0$^*$ & +0.3 & +1.5$^*$ & +0.4$^*$ & +1.9$^*$ & +1.9$^*$ & +11.3$^*$ & 4.8 & 23.4 \\
Country only & +1.0$^*$ & +3.6$^*$ & 0.0 & +0.3 & +0.2 & +0.4 & +1.5$^*$ & +8.3$^*$ & 2.6 & 15.4 \\
Toponym-free (country + landform types) & +0.6 & +2.5$^*$ & \textminus{}0.1 & +0.1 & +0.1 & +0.5 & +1.4$^*$ & +8.0$^*$ & 2.2 & 14.5 \\
\midrule
Country only, main setting$^\dagger$ & +1.2$^*$ & +4.2$^*$ & +0.1 & +1.0$^*$ & +0.1 & +0.4 & +1.4$^*$ & +7.9$^*$ & 2.6 & 15.5 \\
\quad share of All prompts & -- & 53\% & -- & 47\% & -- & 19\% & -- & 69\% & -- & -- \\
\midrule
Population prior$^\S$ & 0.0 & 0.0 & 0.0 & 0.0 & 0.0 & 0.0 & \textminus{}0.1 & +0.1 & -- & -- \\
Density prior$^\S$ & 0.0 & 0.0 & 0.0 & 0.0 & 0.0 & 0.0 & 0.0 & 0.0 & -- & -- \\
\midrule
Shuffled (within country) & +0.8$^*$ & +4.8$^*$ & 0.0 & +1.4$^*$ & +0.1 & +0.7 & +1.5$^*$ & +8.5$^*$ & 2.5 & 15.4 \\
True $-$ Shuffled (sub-country) & +1.2$^*$ & +3.2$^*$ & +0.3$^*$ & +0.7$^*$ & +0.6$^*$ & +1.3$^*$ & +0.3 & +3.0$^*$ & +3.2$^*$ & +10.9$^*$ \\
\bottomrule
\end{tabular}

\end{adjustbox}
\caption{\textbf{Which text carries the gain.} Gain in points over each model alone on the \sparse test half; last two columns: accuracy of the \prior alone (\%). Variants are retuned unless marked $^\dagger$ (main setting, not retuned). Toponym-free keeps only country and landform types; Shuffled permutes cell texts among the cells of each country, and True $-$ Shuffled is the sub-country part of the gain. $^\S$Image-independent priors (GeoNames population, MP-16 photographers per cell), fused and tuned the same way: the rule keeps $\beta{=}0$ for GeoCLIP, G3 and GeoRanker, and the nonzero $\beta$ it selects for OSV-5M changes accuracy by at most 0.1 points. $^*$: 95\% photographer-bootstrap CI above 0.}
\label{tab:ablation}
\end{table*}

\begin{table}[t]
\centering\small
\setlength{\tabcolsep}{3.6pt}
\begin{adjustbox}{max width=\linewidth}
\begin{tabular}{lrrrrr}
\toprule
Model & Sparse & Dense & Im2GPS3k & YFCC4k & OSV \\
\midrule
\textit{Text prior alone (\%)} & \textit{26.3} & \textit{38.0} & \textit{60.2} & \textit{51.9} & \textit{47.0} \\
\midrule
StreetCLIP hier. & \textminus1.3 & \textminus1.4$^*$ & +1.8 & +0.1 & \textminus2.8$^*$ \\
GeoCLIP & \textbf{\textminus4.9$^*$} & \textminus0.5 & +4.0$^*$ & -- & \textminus5.3$^*$ \\
GeoCLIP\,+\,prior & +3.1$^*$ & +6.3$^*$ & +8.3$^*$ & -- & +2.7$^*$ \\
G3 & \textbf{\textminus3.9$^*$} & +1.9$^*$ & +8.4$^*$ & +4.4$^*$ & \textminus6.5$^*$ \\
G3\,+\,prior & \textminus1.7 & +4.4$^*$ & +10.6$^*$ & +8.2$^*$ & \textminus2.5$^*$ \\
GeoRanker & \textminus1.0 & +6.0$^*$ & +13.6$^*$ & +8.2$^*$ & +0.1 \\
GeoRanker\,+\,prior & +1.1 & +8.2$^*$ & +14.0$^*$ & +10.5$^*$ & +2.0$^*$ \\
OSV-5M & \textbf{\textminus16.6$^*$} & \textminus16.7$^*$ & \textminus17.5$^*$ & \textminus22.6$^*$ & +19.1$^*$ \\
OSV-5M\,+\,prior & \textminus5.1$^*$ & +1.5$^*$ & +3.6$^*$ & +1.8$^*$ & +22.9$^*$ \\
\bottomrule
\end{tabular}
\end{adjustbox}
\caption{\textbf{Specialized geolocators against the text prior alone}, accuracy at 750\,km minus the text prior's (points; first row: the text prior's own accuracy). $^*$: 95\% photographer-bootstrap CI excludes 0. Bold: significantly below the text prior on Sparse-YFCC.}
\label{tab:textalone}
\end{table}

\begin{figure}[t]
\centering
\IfFileExists{fig/fig_country_decomp.pdf}{\includegraphics[width=\linewidth]{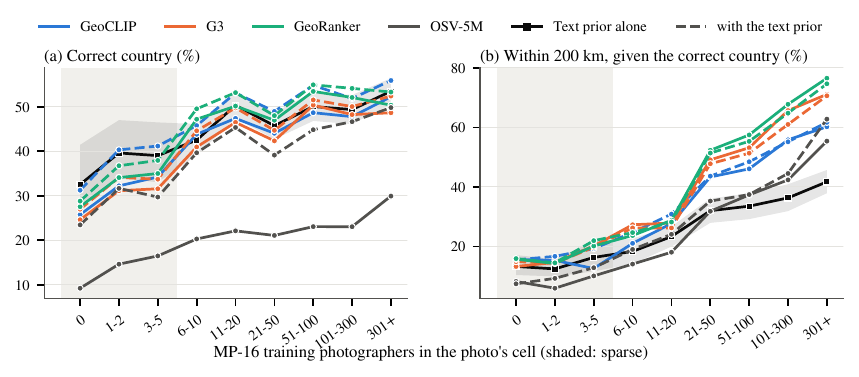}}{\pendingbox{0.95\linewidth}{\textbf{Country vs within-country error by coverage} (\texttt{run\_pending.sh country} $\to$ \texttt{fig\_country\_decomp.pdf}).}}
\caption{\textbf{Country vs within-country error across coverage.} (a) Share of photos placed in the correct country (country of the nearest GeoNames populated place, for the truth and the prediction); (b) accuracy within 200\,km among photos placed in the correct country. Solid: model alone; dashed: with the \prior; black squares: the \prior alone (band: 95\% photographer-bootstrap CI). Flickr photos (\sparse test half and \dense) in the 9 coverage bins; shaded: sparse bins. In sparse cells every model finds the country less often than the \prior; within the correct country the MP-16 models match or beat it.}
\label{fig:country}
\end{figure}

\begin{table*}[t]
\centering\small
\setlength{\tabcolsep}{4.2pt}
\begin{adjustbox}{max width=\linewidth}
\begin{tabular}{llrrrrrrrrrr}
\toprule
 & & \multicolumn{2}{c}{Sparse-YFCC} & \multicolumn{2}{c}{Dense-YFCC} & \multicolumn{2}{c}{Im2GPS3k} & \multicolumn{2}{c}{YFCC4k} & \multicolumn{2}{c}{OSV-5M} \\
\cmidrule(lr){3-4} \cmidrule(lr){5-6} \cmidrule(lr){7-8} \cmidrule(lr){9-10} \cmidrule(lr){11-12}
Model & & 25\,km & 2500\,km & 25\,km & 2500\,km & 25\,km & 2500\,km & 25\,km & 2500\,km & 25\,km & 2500\,km \\
\midrule
GeoCLIP & alone & 0.7 & 48.3 & 11.6 & 62.4 & 32.0 & 81.9 & -- & -- & 1.2 & 73.0 \\
 & +\,prior & 0.5\,{\scriptsize(\textminus0.2)} & 56.0\,{\scriptsize(+7.7$^*$)} & 11.8\,{\scriptsize(+0.3)} & 67.3\,{\scriptsize(+4.9$^*$)} & 33.6\,{\scriptsize(+1.6$^*$)} & 85.2\,{\scriptsize(+3.3$^*$)} & -- & -- & 1.7\,{\scriptsize(+0.5$^*$)} & 78.7\,{\scriptsize(+5.7$^*$)} \\
\addlinespace[2pt]
G3 & alone & 0.3 & 48.1 & 14.6 & 62.5 & 36.5 & 83.5 & 19.8 & 76.3 & 2.2 & 70.8 \\
 & +\,prior & 0.3\,{\scriptsize(0.0)} & 50.0\,{\scriptsize(+1.9$^*$)} & 13.8\,{\scriptsize(\textminus0.8$^*$)} & 65.3\,{\scriptsize(+2.8$^*$)} & 36.4\,{\scriptsize(\textminus0.1)} & 85.2\,{\scriptsize(+1.8$^*$)} & 20.4\,{\scriptsize(+0.6$^*$)} & 78.0\,{\scriptsize(+1.7$^*$)} & 2.4\,{\scriptsize(+0.3)} & 73.4\,{\scriptsize(+2.7$^*$)} \\
\addlinespace[2pt]
GeoRanker & alone & 0.5 & 51.9 & 17.3 & 65.3 & 41.9 & 87.7 & 21.6 & 77.8 & 4.3 & 75.9 \\
 & +\,prior & 0.3\,{\scriptsize(\textminus0.1)} & 53.7\,{\scriptsize(+1.8$^*$)} & 16.6\,{\scriptsize(\textminus0.8$^*$)} & 67.7\,{\scriptsize(+2.4$^*$)} & 41.2\,{\scriptsize(\textminus0.6)} & 87.6\,{\scriptsize(\textminus0.1)} & 22.3\,{\scriptsize(+0.8$^*$)} & 79.2\,{\scriptsize(+1.5$^*$)} & 4.2\,{\scriptsize(\textminus0.1)} & 77.5\,{\scriptsize(+1.6$^*$)} \\
\addlinespace[2pt]
OSV-5M & alone & 0.0 & 30.8 & 3.8 & 41.9 & 13.2 & 65.5 & 5.1 & 52.7 & 16.1 & 80.3 \\
 & +\,prior & 0.1\,{\scriptsize(0.0)} & 51.4\,{\scriptsize(+20.6$^*$)} & 7.0\,{\scriptsize(+3.1$^*$)} & 63.6\,{\scriptsize(+21.7$^*$)} & 19.8\,{\scriptsize(+6.6$^*$)} & 81.8\,{\scriptsize(+16.3$^*$)} & 9.8\,{\scriptsize(+4.8$^*$)} & 74.1\,{\scriptsize(+21.4$^*$)} & 15.7\,{\scriptsize(\textminus0.3)} & 85.3\,{\scriptsize(+5.0$^*$)} \\
\bottomrule
\end{tabular}
\end{adjustbox}
\caption{Main table at 25 and 2500\,km; change with the text prior in brackets. $^*$: 95\% CI excludes 0 (uncorrected); the sign shows gain or loss.}
\label{tab:supp_main}
\end{table*}

\begin{table}[t]
\centering\small
\setlength{\tabcolsep}{3.6pt}
\begin{adjustbox}{max width=\linewidth}
\begin{tabular}{lrrrrr}
\toprule
Model & Sparse & Dense & Im2GPS3k & YFCC4k & OSV \\
\midrule
\textit{Text prior alone (\%)} & \textit{5.7} & \textit{16.3} & \textit{36.3} & \textit{28.0} & \textit{14.6} \\
\midrule
StreetCLIP hier. & \textminus1.1$^*$ & +0.9 & +3.5 & +0.2 & \textminus1.3$^*$ \\
GeoCLIP & \textminus0.9 & +5.1$^*$ & +9.4$^*$ & -- & \textminus1.4$^*$ \\
GeoCLIP\,+\,prior & +1.0 & +7.9$^*$ & +12.8$^*$ & -- & +3.3$^*$ \\
G3 & \textminus0.8 & +7.5$^*$ & +14.3$^*$ & +6.6$^*$ & \textminus2.0$^*$ \\
G3\,+\,prior & \textminus0.4 & +8.1$^*$ & +16.0$^*$ & +8.9$^*$ & \textminus0.4 \\
GeoRanker & \textminus0.3 & +10.4$^*$ & +21.3$^*$ & +9.5$^*$ & +2.0$^*$ \\
GeoRanker\,+\,prior & +0.4 & +10.9$^*$ & +21.5$^*$ & +10.9$^*$ & +3.0$^*$ \\
OSV-5M & \textminus4.4$^*$ & \textminus7.5$^*$ & \textminus10.2$^*$ & \textminus15.4$^*$ & +32.9$^*$ \\
OSV-5M\,+\,prior & \textminus2.6$^*$ & +1.9$^*$ & +5.5$^*$ & 0.0 & +33.9$^*$ \\
\bottomrule
\end{tabular}
\end{adjustbox}
\caption{Model minus text prior alone at 200\,km (points). $^*$: CI excludes 0.}
\label{tab:textalone200}
\end{table}

\begin{table}[t]
\centering\small
\setlength{\tabcolsep}{3.2pt}
\begin{adjustbox}{max width=\linewidth}
\begin{tabular}{lrrrrr}
\toprule
 & Sparse 0 & Sparse 1--5 & Dense 6--20 & Dense 101+ & Im2GPS3k \\
\midrule
Text prior alone & 8.6 & 5.1 & 14.7 & 25.3 & 42.3 \\
Qwen3-VL-8B & 4.3 & 5.1 & 4.4 & 38.7 & 50.0 \\
Qwen3-VL-32B & 4.3 & 7.6 & 7.4 & 28.0 & 47.4 \\
Qwen2.5-VL-72B & 5.7 & 3.8 & 8.8 & 38.7 & 56.4 \\
Qwen2.5-VL-72B\,+\,prior & 5.7 & 5.1 & 10.3 & 37.3 & 64.1 \\
\midrule
StreetCLIP hier. & 5.7 & 1.3 & 14.7 & 29.3 & 42.3 \\
\midrule
GeoCLIP & 2.9 & 13.9 & 16.2 & 36.0 & 48.7 \\
G3 & 2.9 & 10.1 & 7.4 & 38.7 & 53.8 \\
GeoRanker & 5.7 & 12.7 & 13.2 & 44.0 & 61.5 \\
GeoCLIP\,+\,prior & 7.1 & 20.3 & 14.7 & 34.7 & 51.3 \\
GeoRanker\,+\,prior & 5.7 & 11.4 & 13.2 & 45.3 & 60.3 \\
\bottomrule
\end{tabular}
\end{adjustbox}
\caption{Accuracy (\% within 200\,km) on the test-half photos of a coverage-stratified set (one photo per photographer; 70, 79, 68, 75 and 78 photos in the five groups; groups by MP-16 training photographers in the cell). Open MLLMs: zero-shot, most-agreed of 5 samples. Per-group 95\% CIs are about $\pm$10--13 points, so the text compares pooled groups.}
\label{tab:mllm200}
\end{table}

A uniform prior over inhabited cells changes no predictions under our fusion rule, since candidates outside text cells already receive the lowest prior value.

\IfFileExists{tables/tab_shuffle_other.tex}{\begin{table}
\centering\small
\setlength{\tabcolsep}{3pt}
\begin{adjustbox}{max width=\linewidth}
\begin{tabular}{llrrrr}
\toprule
 & & \multicolumn{2}{c}{200\,km} & \multicolumn{2}{c}{750\,km} \\
\cmidrule(lr){3-4} \cmidrule(lr){5-6}
Set & Model & gain & true$-$shuf. & gain & true$-$shuf. \\
\midrule
Im2GPS3k & GeoCLIP & +3.44$^*$ & +7.88$^*$ & +4.28$^*$ & +5.02$^*$ \\
Im2GPS3k & G3 & +1.68$^*$ & +1.74$^*$ & +2.17$^*$ & +1.11 \\
Im2GPS3k & GeoRanker & +0.21 & +1.95$^*$ & +0.35 & +0.87$^*$ \\
Im2GPS3k & OSV-5M & +15.78$^*$ & +8.98$^*$ & +21.18$^*$ & +5.97$^*$ \\
\midrule
Dense & GeoCLIP & +2.87$^*$ & +6.82$^*$ & +6.73$^*$ & +6.24$^*$ \\
Dense & G3 & +0.53 & +1.50$^*$ & +2.45$^*$ & +1.30$^*$ \\
Dense & GeoRanker & +0.58 & +1.56$^*$ & +2.19$^*$ & +1.59$^*$ \\
Dense & OSV-5M & +9.38$^*$ & +5.50$^*$ & +18.19$^*$ & +5.90$^*$ \\
\midrule
YFCC4k & G3 & +2.36$^*$ & +1.81$^*$ & +3.77$^*$ & +1.91$^*$ \\
YFCC4k & GeoRanker & +1.46$^*$ & +1.53$^*$ & +2.36$^*$ & +1.46$^*$ \\
YFCC4k & OSV-5M & +15.37$^*$ & +9.20$^*$ & +24.32$^*$ & +8.12$^*$ \\
\midrule
OSV-5M & GeoCLIP & +4.66$^*$ & +5.04$^*$ & +7.93$^*$ & +4.58$^*$ \\
OSV-5M & G3 & +1.67$^*$ & +1.66$^*$ & +4.07$^*$ & +1.86$^*$ \\
OSV-5M & GeoRanker & +1.06$^*$ & +1.44$^*$ & +1.88$^*$ & +1.03$^*$ \\
OSV-5M & OSV-5M & +1.01$^*$ & +2.00$^*$ & +3.85$^*$ & +1.77$^*$ \\
\bottomrule
\end{tabular}
\end{adjustbox}
\caption{\textbf{Within-country shuffle on the other test sets.} Gain of each model with the text prior over the model alone, and true minus shuffled text (cell texts permuted among the cells of each country, 5 permutations, at the method's setting, not retuned). $^*$: 95\% photographer-bootstrap CI excludes 0 (sequences for OSV-5M; $B{=}2{,}000$, uncorrected).}
\label{tab:shuffle_other}
\end{table}
}{\begin{table}[t]
\centering\small
\pendingbox{0.95\linewidth}{Within-country shuffle on Im2GPS3k, \dense, YFCC4k and OSV-5M (\texttt{run\_pending.sh numbers} writes \texttt{shuffle336/tab\_shuffle\_other.tex}; copy it to \texttt{tables/}).}
\caption{Shuffle control on the other test sets.}
\label{tab:shuffle_other}
\end{table}}

\begin{table}
\centering\small
\setlength{\tabcolsep}{3pt}
\begin{adjustbox}{max width=\linewidth}
\begin{tabular}{lrrrr}
\toprule
 & \multicolumn{2}{c}{Gap slope, street view} & \multicolumn{2}{c}{Prior-gain slope, Flickr} \\
\cmidrule(lr){2-3} \cmidrule(lr){4-5}
Model & 200\,km & 750\,km & 200\,km & 750\,km \\
\midrule
GeoCLIP & +0.4 & \textminus1.5 & +0.5 & \textminus0.2 \\
G3 & +3.1$^*$ & +3.0$^*$ & +0.0 & \textminus0.2 \\
GeoRanker & +6.2$^*$ & +2.7$^*$ & \textminus0.1 & \textminus0.1 \\
OSV-5M & \textminus0.4 & \textminus3.0$^*$ & +4.9$^*$ & +2.6$^*$ \\
\bottomrule
\end{tabular}
\end{adjustbox}
\caption{Left: within-country gap slope to the \prior on the OSV-5M street-view test half, coverage counted in MP-16 photographers (points per decade). Right: within-country slope of the prior's own gain (model + prior minus model) on Flickr; near zero for the MP-16 models (CIs about $\pm$0.5). OSV-5M's positive slope reflects place-name text working best in well-known places, where OSV-5M is less often at its floor. $^*$: CI excludes 0.}
\label{tab:supp_slopes}
\end{table}

\section{Example photos}
\begin{figure*}[t]
\centering
\IfFileExists{fig/fig_examples.pdf}{\includegraphics[width=\linewidth]{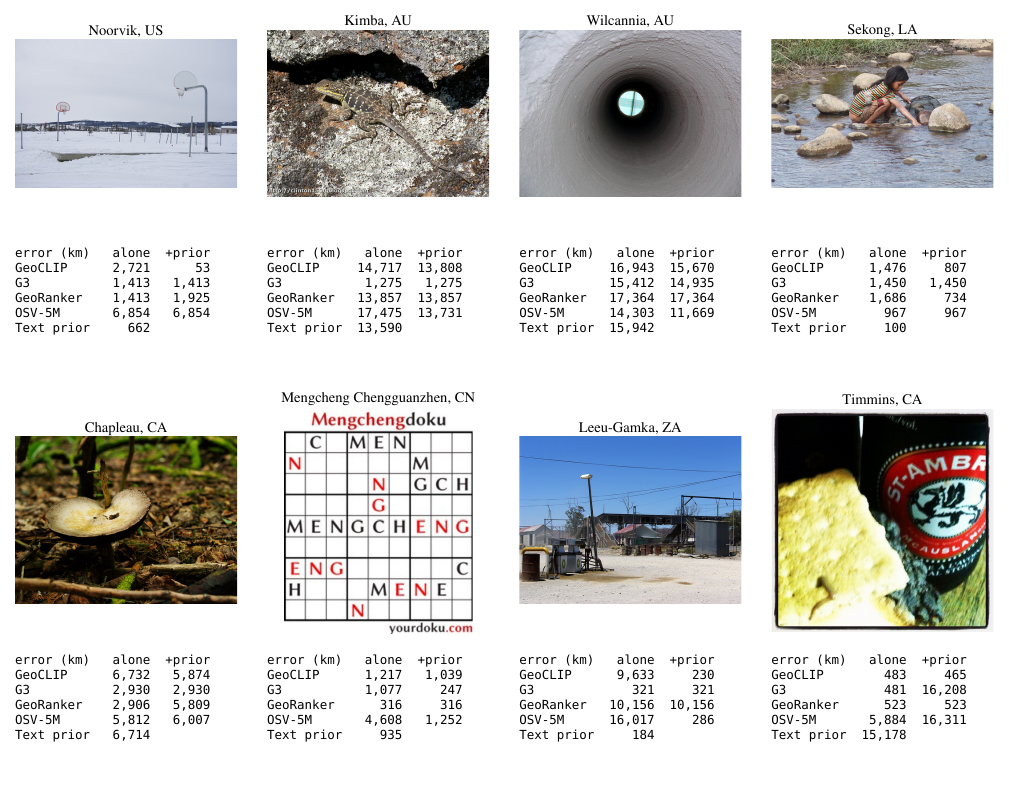}}{\pendingbox{0.9\linewidth}{\textbf{Example photos from sparse cells, sampled at random} (\texttt{run\_pending.sh examples} $\to$ \texttt{fig\_examples.pdf}).}}
\caption{\textbf{Random examples from photo-less cells.} Eight \sparse test-half photos drawn uniformly at random (seed 0) from cells with no MP-16 training photographer, not selected; title: nearest GeoNames place. Error in km for each model alone and with the \prior, and for the \prior alone.}
\label{fig:supp_examples}
\end{figure*}

\cref{fig:supp_examples} shows eight \sparse test-half photos from cells with no
MP-16 training photographer, drawn uniformly at random (seed 0) rather than
selected, with the error of each model alone, with the \prior, and of the \prior
alone. They show the kind of photo these cells contain, not the method's best cases.

\section{OSV-5M and G3 candidate variants}

For OSV-5M, tuning on Flickr alone selects $\beta$ at the top of the grid and turns the fusion into a near-switch to the \prior; it gains up to +14.6 at 750\,km on \sparse but loses 6.7 points at 200\,km on OSV-5M itself.
Adding a confidence gate and the OSV-5M no-harm constraint gives the selected setting: OSV-5M changes by $-$0.3 (n.s.) at 25\,km and +1.0 / +3.9 at 200 / 750\,km on its own domain, while keeping large gains on Flickr.
For G3, adding the 3 to 20 cells that the \prior ranks highest as extra candidates puts G3 above the \prior on \sparse (+1.3 to +1.7 at 200\,km) and on OSV-5M, but lowers Im2GPS3k accuracy at 25\,km from 36.5\% to 29.7--26.7\%.
Adding cells only when the top retrieval similarity is low passes the validation constraint but costs 1.3 points at 25\,km on the Im2GPS3k test half, and label-free signals do not identify the photos that need it (best test AUROC 0.44--0.47 on \sparse, against a pre-set bar of 0.75).

\section{YFCC4k leakage audit}

\cref{tab:leak} shows how much photographer leakage inflates G3's accuracy on YFCC4k.

\begin{table}[t]
\centering\small
\setlength{\tabcolsep}{3pt}
\begin{adjustbox}{max width=\linewidth}
\begin{tabular}{lrrr}
\toprule
Leak group (leaky $\to$ masked) & Photos & \acc{25} change & Share \\
\midrule
Photo itself in database & 138 & 59.4 $\to$ 18.1 & $\approx$\textminus1.3 \\
Same author within 25\,km & 2,353 & 31.8 $\to$ 20.1 & $\approx$\textminus6.1 \\
Same author, none within 25\,km & 471 & \textminus0.4 (n.s.) & $\approx$0 \\
Clean & 1,573 & +0.8 (n.s.) & $\approx$0 \\
\midrule
All (full G3) & 4,535 & 26.9 $\to$ 19.8 & \textminus7.1 \\
\bottomrule
\end{tabular}
\end{adjustbox}
\caption{G3 on YFCC4k with a leaky vs an author-masked retrieval database (same MP-16 features). Most of the inflation comes from the same photographer's nearby photos, not exact duplicates (photo-ID deduplication removes 1.1 points). By method at 25\,km: retrieval top-1 $-$10.0, G3 $-$7.1, G3 + prior $-$6.5. Leakage therefore also understates the prior's YFCC4k gain by 0.5--1 point, entirely in the leak groups. Share: change in overall accuracy from each group under full author masking. Removing only the exact duplicates lowers accuracy by 1.1 points, less than the 1.3 of the first row, because the duplicated photos keep their same-author neighbors.}
\label{tab:leak}
\end{table}

\section{Frontier MLLM}
\label{sec:supp_gemini}

Gemini 3.8 Flash, zero-shot with five ranked guesses, on the full 750-photo stratified set (both halves; \cref{tab:mllm} shows its test half) (accuracy at 1 / 25 / 200 / 750 / 2500\,km): sparse (300 photos) 7.0 / 14.0 / 30.3 / 61.7 / 78.3; dense (300) 21.0 / 36.3 / 47.3 / 60.3 / 77.0; Im2GPS3k (150) 29.3 / 60.7 / 74.7 / 81.3 / 91.3.
On the 149 sparse test-half photos of \cref{tab:mllm} it is 23.5 points above the \prior at 750\,km (64.4\% vs 40.9\%); the prior does not improve it there.
Its 750\,km accuracy is flat across coverage (61.7\% sparse, 60.3\% dense) while its 25\,km accuracy rises (14.0\% to 36.3\%). Our test photos are public Flickr images whose pages carry their geotags; benchmark contamination has been documented for multimodal LLMs, vision--language models retain information about individual training images~\cite{NEURIPS2024_5ab6f836,li2024membershipinferenceattackslarge}, recent geolocation studies build new held-out images because Im2GPS3k and YFCC4k may be in LLM training corpora~\cite{li-etal-2026-pixels-places}, and generative VLMs geolocate social-media photos far better than generic street-level images \cite{grainge2025assessing}. Separating knowledge from memorization needs images posted after the model's training cutoff.

\section{Additional analyses}
\label{sec:supp_more}

\paragraph{Places only vs all descriptions.}
Town descriptions alone are slightly better than the full set, and validation accuracy also prefers them for all four models (\eg GeoCLIP 10.13\% vs 9.58\% within 200\,km).
Our description set was fixed before this ablation, and every result in the paper uses it; adding the description type to the tuning grid would select towns only, so the reported gains are conservative.

Retuned, country-only text gives G3 only about 11\%: at G3's setting, it costs 0.3 points at 200\,km on validation, so the rule picks a weaker setting.

GeoRanker's hits within 1\,km on +B (1.17\% of photos, base 0.10\%) come from 50 different added photographers, none of them the test photographer, and 4 share the test photo's geotag. Dropping test photos with a near-identical added neighbor (CLIP cosine $\ge$0.95, 36 photos) leaves 1.12\%.

\end{document}